\documentclass[10pt,twocolumn,letterpaper]{article}
\usepackage[pagenumbers]{cvpr}

\newcommand{\actionmap}{\mathbf{A}}

\newcommand{\R}{\mathbb{R}}
\usepackage{xspace}
\usepackage{tikz}
\usetikzlibrary{arrows.meta,positioning,fit,calc}
\usepackage{enumitem}
\usepackage{booktabs}
\usepackage{multirow}
\usepackage{amsthm}
\usepackage[normalem]{ulem}

\definecolor{cvprblue}{rgb}{0.21,0.49,0.74}
\usepackage[pagebackref,breaklinks,colorlinks,allcolors=cvprblue]{hyperref}
\def\confName{CVPR}
\usepackage{comment}

\def\confYear{2027}
\title{Mira-Action: Canonical Visual Action Maps for Robotic World Models}
\author{
    Zeyuan He$^{1,2,*}$ \quad
    Tianjia Liu$^{1,*}$ \quad
    Yang-Tian Sun$^{1,*,\dagger}$ \quad
    Zehuan Huang$^{3}$ \\[3pt]
    Rui Wang$^{4}$ \quad
    Yan-Pei Cao$^{3}$ \quad
    Li Jiang$^{2}$ \quad
    Xiaojuan Qi$^{1,\ddagger}$ \\[5pt]
    $^{1}$The University of Hong Kong \quad
    $^{2}$The Chinese University of Hong Kong, Shenzhen \\
    $^{3}$VAST \quad
    $^{4}$Southern University of Science and Technology \\[3pt]
    {\small
    $^{*}$Equal Contribution \quad
    $^{\dagger}$Project Leader \quad
    $^{\ddagger}$Corresponding Author}
}
\begin{document}
\maketitle
\begin{abstract}
Pretrained video diffusion models provide rich priors over motion and interaction, but low-dimensional, embodiment-specific robot commands lack direct alignment with their visual representations. We introduce \textbf{Mira-Action}, a visual action representation that expresses robot motion as sequences of pixel-aligned canonical coordinate maps (CCMs). Each valid robot pixel stores the normalized coordinates of its corresponding surface point in a fixed reference pose, providing consistent surface encoding across time and views independently of texture and illumination. Mira-Action serves as both a conditioning signal for action-conditioned world modeling and a prediction target for robot action prediction. This formulation supports action recovery from RGB videos and joint prediction of future videos and visual action maps. Predicted maps are converted into executable actions through either a learned neural decoder or an optimization-based solver, with the latter exploiting canonical surface correspondences without additional training. Mira-Action also provides a common visual format for cross-embodiment training, with robot-specific action decoding. Experiments on RoboTwin2.0 demonstrate improved video prediction, action recovery, and policy performance. Real-world manipulation experiments demonstrate robustness to visual distractors and changes in object position. Additional RGB-CCM pretraining experiments further suggest that Mira-Action is scalable.
\par\noindent\textbf{Project Page:} \href{https://vast-eden.ai/?p=mira-action}{https://vast-eden.ai/?p=mira-action}
\end{abstract}

\begin{figure*}[t]
    \centering
    \includegraphics[width=\textwidth]{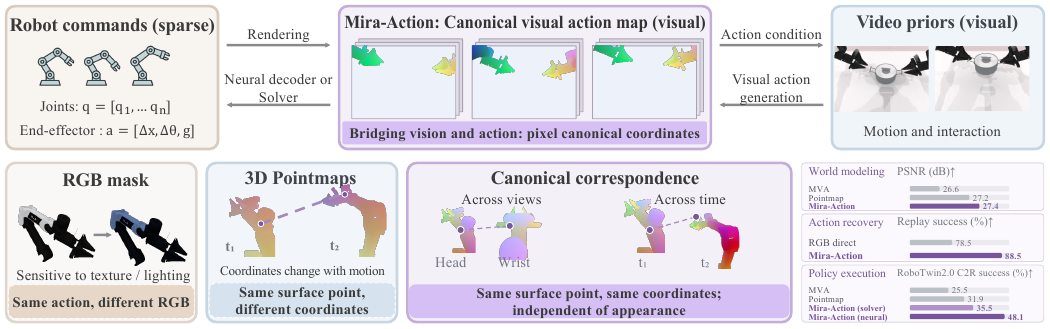}
    \caption{\textbf{Mira-Action bridges robot commands and pretrained video models.} Its pixel-aligned canonical coordinates preserve surface correspondence across views and time, independently of appearance. Mira-Action supports action conditioning and visual action generation, with executable actions recovered through a neural decoder or a training-free geometric solver.}
    \label{fig:teaser}
    \vspace{-1em}
\end{figure*}

\section{Introduction}
\label{sec:intro}

Robotic world models aim to predict how an environment evolves under robot actions, connecting visual prediction to physical interaction. Pretrained video diffusion models offer a promising foundation: large-scale visual pretraining provides rich priors over motion, object interactions, and scene evolution~\cite{wan,cosmos,genie,uwm}. These priors are particularly valuable for robotics, where collecting interaction data is costly and typically covers only a limited range of robots and environments. An effective action interface is therefore essential for adapting video diffusion models to robotic world modeling across diverse manipulation tasks.

However, video models operate on dense visual sequences, whereas robot actions are typically specified as low-dimensional commands, such as joint angles or end-effector poses. This requires video models to learn an additional mapping between robot commands and visual observations, complicating the use of pretrained video priors for robotic world modeling~\cite{chen2026bridgev2w}. Visual action representations offer a promising alternative by expressing robot motion in a dense, image-aligned form. However, existing designs have several limitations. RGB-based representations, such as Masked Visual Actions~\citep{maskedvisualactions}, are {appearance-dependent}, entangling motion with texture and illumination. Pointmap-based representations~\citep{kinema4d,pointaction} encode the current 3D positions of robot surface points, whose coordinates change as the robot moves, leaving the video model to infer surface correspondence across frames. Moreover, prior methods typically rely on {additionally trained neural decoders} (e.g., Action DiT) to recover executable robot commands. An ideal representation should therefore be \emph{rendering-invariant} and support \emph{training-free bidirectional conversion} with robot commands.


We introduce \emph{Mira-Action} (\emph{Canonical Visual Action Maps}), a simple yet effective visual action representation that expresses robot motion as sequences of pixel-aligned canonical coordinate maps (CCMs). Each CCM assigns every valid robot pixel the normalized 3D coordinates of its corresponding surface point in a fixed canonical pose. This design offers two key advantages. First, as a dense visual representation, Mira-Action can be encoded into the same latent space as RGB frames, enabling \emph{effective reuse of pretrained video generation priors}. Second, explicit canonical surface correspondences support two action-decoding routes: a learned neural decoder and \emph{a training-free optimization-based solver} (Figure~\ref{fig:teaser}). As reported in Table~\ref{tab:actiondecodingcomparison}, Mira-Action enables more accurate solver-based action decoding than pointmaps, demonstrating its advantage in recovering executable robot commands.

Mira-Action unifies action-conditioned world modeling and robot action prediction within the same video diffusion framework by varying which RGB and CCM sequences serve as conditioning inputs or prediction targets (Figure~\ref{fig:method}).
\textbf{First}, for \emph{action-conditioned world modeling}, CCM sequences condition a video diffusion model with dense, pixel-aligned motion cues, helping it relate robot movement to the resulting scene dynamics. \textbf{Second}, for \emph{robot action prediction}, CCM sequences serve as prediction targets, allowing the model to generate robot motion as pixel-aligned maps using its pretrained video generation capabilities. This supports both action recovery from observed or generated RGB videos and joint prediction of future videos and CCM sequences from current observations. Predicted CCM sequences are converted into executable actions through either a \emph{learned neural decoder} or an \emph{optimization-based solver}. The solver recovers robot commands by fitting canonical surface correspondences using known robot geometry, kinematics, and camera calibration, without additional training. \textbf{Moreover}, CCMs support joint training across different embodiments, while the solver converts predicted maps into executable actions for each robot without additional decoder training.

Experiments on RoboTwin2.0~\citep{chen2025robotwin} demonstrate Mira-Action's effectiveness in both action-conditioned world modeling and robot action prediction. For action-conditioned world modeling, Mira-Action achieves the highest SSIM (0.814) and PSNR (27.45\,dB) among the evaluated methods. For action recovery from videos, it improves replay success from 78.5\% to 88.5\%. Joint prediction of future videos and CCM sequences enables policy execution, achieving 48.1\% average success with a neural decoder and 35.5\% with a training-free solver under out-of-distribution perturbations. Both variants outperform RGB-mask (25.5\%) and pointmap (31.9\%) representations, while the neural-decoder variant also surpasses OpenWAM~\cite{wang2026openwam} (45.1\%). Furthermore, with RGB-CCM pretraining on over 500 hours of multi-embodiment data, our solver-based policy achieves \textbf{64.75\%} average success on RoboTwin2.0, suggesting Mira-Action's scalability. Real-world experiments on a Unitree G1-D further demonstrate robustness to visual distractors and changes in object position.

Our contributions are threefold:
\begin{itemize}[leftmargin=1.25em]
\item We introduce \textbf{Mira-Action}, a visual action representation that encodes robot motion as pixel-aligned maps of canonical surface coordinates. It provides consistent surface encoding across time and views, independently of texture and illumination, in a common visual format across embodiments.
\item We present a video diffusion framework that uses Mira-Action as both a conditioning signal and a prediction target, supporting action-conditioned world modeling, action recovery, and joint video-action prediction. Executable actions are recovered through a learned neural decoder or an optimization-based solver, with the latter requiring no additional training.
\item We demonstrate improved video prediction, action recovery, and policy performance on RoboTwin2.0, and validate real-world policy execution under visual distractors and changes in object positions.
\end{itemize} 

\section{Related Work}
\label{sec:related}

\paragraph{Video world models for robotic manipulation.} Pretrained video generative models provide visual priors over motion and interaction that can be adapted to robotic manipulation tasks~\cite{wan,cosmos,genie, bi2026motus, ye2026worldactionmodelszeroshot, unipi, uniwave, sun2026stereo}. Action-conditioned world models such as Ctrl-World~\cite{ctrlworld} and IRASim~\cite{irasim} predict future video frames given robot actions, enabling policy evaluation and improvement through imagined rollouts. Video generation also supports policy learning: DreamGen~\cite{dreamgen} uses inverse dynamics models to annotate generated videos with pseudo-actions for downstream policy training. Moreover, pretrained video generative models can serve as backbones for robotic manipulation policies~\cite{AHA-WAM, uvam, kim2026cosmos, GR1, VPP, skelwam}. World-action models (WAMs) such as OpenWAM~\cite{wang2026openwam} adapt these models to jointly predict future observations and robot actions. However, low-dimensional robot actions are not naturally aligned with the visual representations learned by pretrained video models, requiring the models to learn an additional mapping from actions to visual observations~\cite{maskedvisualactions, pointaction}. To address this challenge, our Mira-Action represents robot actions as pixel-aligned visual signals, allowing video models to model actions directly in their visual space.

\paragraph{Visual action representations.} Visual action representations express robot actions in image space to align control signals with visual observations~\cite{pointaction, kinema4d, maskedvisualactions, actionimages, preciseaction, RoFacto, chen2026bridgev2w, dream4act}. Appearance-based approaches such as Masked Visual Actions~\cite{maskedvisualactions} use masked robot RGB trajectories, but retain texture and illumination variations unrelated to motion. Rendering-based approaches, such as visual action prompts~\cite{preciseaction}, represent robot motion through projected skeletons, providing structural cues but lacking dense 3D information. To address these limitations, recent works such as PointAction~\cite{pointaction} and Kinema4D~\cite{kinema4d} represent robot motion using pointmaps, where each robot pixel stores the 3D position of the corresponding surface point. Camera-frame pointmaps change with the viewing camera. Transforming them into a shared world frame removes this dependence, but their coordinates still change as the robot moves, leaving the video model to infer surface correspondence across frames. Mira-Action instead assigns each surface point a fixed, normalized canonical coordinate, making surface correspondence explicit across time and views. \vspace{-1em}

\paragraph{Canonical correspondence.} Canonical representations establish correspondences between observations and a reference surface or coordinate space~\cite{kulkarni2019canonical, kulkarni2020articulationcanonical, chi2021garmentnetscanonical, sun2026mirascenepixelalignedlayoutsgenerative}. DensePose~\cite{densepose} maps image pixels to a human body surface for dense pose estimation, while NOCS~\cite{nocs} predicts normalized object coordinates for category-level pose and size estimation. ANCSH~\cite{ancsh} extends normalized coordinate representations to articulated object pose estimation, and CAPTRA~\cite{captra} uses coordinate prediction for rigid and articulated object pose tracking. These works primarily use canonical correspondence for geometric perception. We adopt this principle as a visual action representation for video modeling: canonical coordinate sequences serve as both action conditions and generation targets, connecting video prediction to executable robot actions.

\section{Mira-Action}
\label{sec:method}

\begin{figure*}[t]
    \centering
    \includegraphics[width=\textwidth]{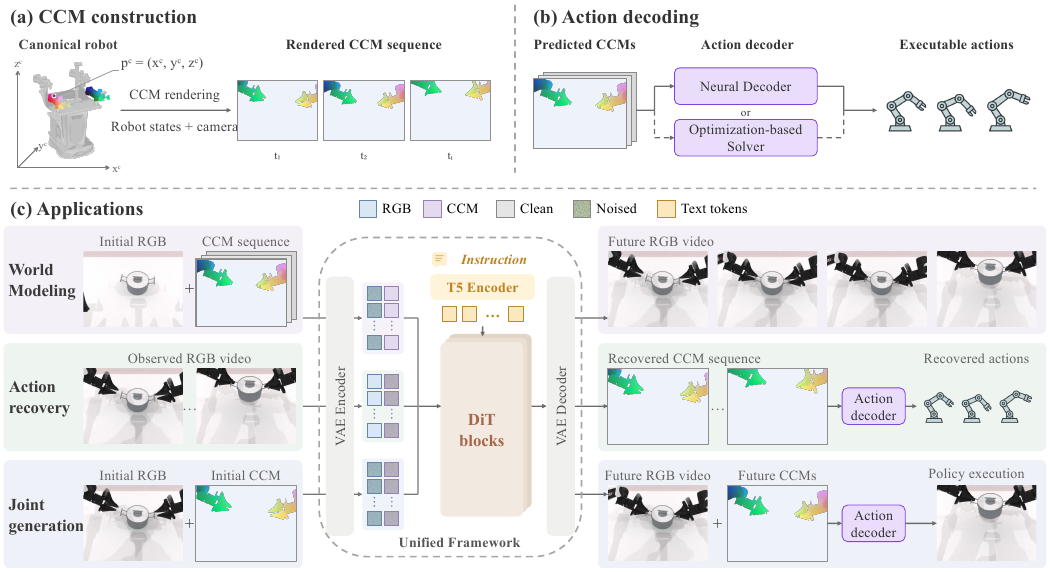}
    \caption{\textbf{Overview of Mira-Action.} (a) Robot motion is rendered as pixel-aligned canonical coordinate maps (CCMs), whose values identify surface points in a fixed canonical robot space. (b) A neural decoder or an optimization-based solver decodes predicted CCMs into executable actions. (c) Different RGB and CCM conditioning patterns support action-conditioned world modeling, action recovery, and joint video-action generation. Clean tokens provide conditioning, while noised tokens represent the prediction targets.}
    \label{fig:method}
\end{figure*}

As illustrated in Figure~\ref{fig:method}, Mira-Action connects robot motion to a video model through pixel-aligned canonical coordinates. We first define the representation and connect it to a pretrained video model, then describe how learned and optimization-based decoders convert it into executable actions. Finally, we formulate its three applications and discuss multi-embodiment training.

\subsection{Preliminaries}

We consider a robot embodiment $e$ with known geometry and kinematics, observed by calibrated head and wrist cameras. At time $t$, $q_t$ denotes its joint configuration and $I_t\in\R^{H\times W\times 3}$ its RGB observation. For each arm, the executable action is $a_t=[\Delta x_t,\Delta\theta_t,g_t]\in\R^7$, where $\Delta x_t,\Delta\theta_t\in\R^3$ are end-effector translation and rotation offsets, and $g_t$ specifies the gripper's open-close state. For bimanual control, we concatenate the two arms' actions.

\subsection{Pixel-Aligned Canonical Coordinate Maps}
\label{sec:representation}

We define a fixed canonical pose for each embodiment. Let $s$ denote a robot surface point and $X_e^0(s)$ its 3D position in this pose. Following the canonical-correspondence principle of NOCS~\cite{nocs}, we normalize these positions as
\begin{equation}
 \phi_e(s)=(X_e^0(s)-b_e)/r_e\in[-1,1]^3,\qquad r_e>0,
 \label{eq:canonical}
\end{equation}
where $b_e$ is the canonical bounding-box center and $r_e$ is half its largest side length. The coordinate system and normalization scale remain fixed for each embodiment and are shared by rendering and action decoding.

Given $q_t$, forward kinematics maps each surface point to its posed position $X_e(s;q_t)$. Projection into the camera and depth-based visibility determine the surface point $s_t(u,v)$ visible at pixel $(u,v)$. We store its canonical coordinates in the map
\begin{equation}
 C_t(u,v)=\phi_e(s_t(u,v)),\qquad M_t(u,v)=1,
 \label{eq:map}
\end{equation}
where $M_t\in\{0,1\}^{H\times W}$ marks visible robot pixels. The resulting visual action representation is $\actionmap_{1:T}=\{(M_t,C_t)\}_{t=1}^{T}$, where $T$ is the sequence length.
As the robot moves, each surface point retains its canonical coordinates while its image location changes. The maps are aligned with the RGB frames in space and time; each embodiment defines canonical coordinates on its own geometry.

\subsection{Connecting Actions to Video Priors}
\label{sec:conditional}

\paragraph{RGB and CCM tokenization.}
We adapt Wan2.2 to process aligned RGB and CCM sequences with a shared video backbone. At each timestep, we concatenate the head and wrist views into a single image, using the same layout for RGB frames and CCMs to preserve pixel alignment. Each stream is encoded separately by the same pretrained VAE and patchified into tokens. We add learned modality embeddings to distinguish RGB from CCM tokens, then concatenate the two sequences along the token dimension. Corresponding tokens use the same spatiotemporal positional encoding, and DiT attention allows information exchange between the streams. The task instruction $\ell$ is encoded by the pretrained text encoder and supplied through cross-attention. Generated latents are decoded separately using the same VAE decoder. \vspace{-1em}

\paragraph{Latent noising.}
We partition RGB and CCM latents into observed conditions and prediction targets according to the task (Sec.~\ref{sec:tasks}). Condition latents remain clean and receive zero noise-level embeddings, while only target latents are noised. Let $z$ denote the clean target latents and $\mathcal{K}$ the observed condition latents. At noise level $\tau\in[0,1]$, we construct
\begin{equation}
 z_\tau=(1-\tau)z+\tau\epsilon,\qquad \epsilon\sim\mathcal{N}(0,I).
 \label{eq:latentnoise}
\end{equation}
The DiT~\cite{dit} processes the clean conditions together with $z_\tau$, using the corresponding noise-level embeddings. During inference, target latents start from Gaussian noise and are iteratively denoised while conditions remain fixed. \vspace{-1em}

\paragraph{Training.}
We update the full DiT and modality embeddings while freezing the VAE and text encoder. We use a flow-matching objective~\cite{flowmatching}, training the model to predict the target velocity $\epsilon-z$:
\begin{equation}
 \mathcal{L}=\mathbb{E}_{z,\mathcal{K},\ell,\tau,\epsilon}
 \left[w(\tau)\left\|v_\psi(z_\tau,\mathcal{K},\ell,\tau)-(\epsilon-z)\right\|^2\right],
 \label{eq:objective}
\end{equation}
where $v_\psi$ is the DiT velocity prediction with parameters $\psi$, and $w(\tau)$ is the scheduler's timestep-dependent weight. The loss is averaged over valid target latent elements, excluding observed conditions and padded timesteps. This retains the pretrained video architecture while adapting it to CCM conditioning and generation.

\subsection{Action Decoding}
\label{sec:actiondecoding}

\begin{figure}[t]
    \centering
    \includegraphics[width=\linewidth]{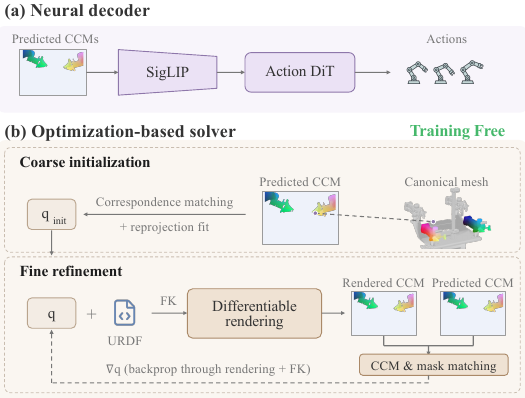}
    \caption{\textbf{Action decoding from predicted CCMs.} (a) A neural decoder uses SigLIP and an action DiT to predict robot actions. (b) The solver matches canonical surface points for coarse initialization, then refines the joint configuration through forward kinematics and differentiable rendering, matching CCM coordinates and foreground masks without additional decoder training.}
    \label{fig:action_decoding}
    \vspace{-1em}
\end{figure}

As illustrated in Figure~\ref{fig:action_decoding}, we convert predicted CCMs into executable actions using either a neural decoder or an optimization-based solver.\vspace{-1em}

\paragraph{Neural decoder.}
Following DreamGen~\citep{dreamgen}, we encode CCM frames with SigLIP~\cite{tschannen2025siglip} and use an action DiT to predict action chunks conditioned on the resulting visual features and the current robot state. \vspace{-1em}

\paragraph{Optimization-based solver.}
Canonical surface correspondence allows us to recover executable actions from predicted CCMs without training an additional action decoder. Given the robot model, camera calibration, and current joint state, we recover the configuration sequence in two stages: coarse initialization and fine refinement.

For coarse initialization, we sample $N$ pixels from the predicted CCM $\widehat C_t$, forming $\Omega_t$, and match their canonical coordinates to reference surface points $\widehat s_t(p)$. The core alignment objective is
\begin{equation}
 q_t^{\mathrm{init}}=\arg\min_q\sum_{p\in\Omega_t}
 \rho\!\left(\pi\!\left(X_e(\widehat s_t(p);q)\right)-p\right),
 \label{eq:solverinit}
\end{equation}
where $\pi$ is the calibrated camera projection and $\rho$ measures robust reprojection error. This aligns the projected surface points with their observed pixel locations through forward kinematics.

For fine refinement, we use forward kinematics and \texttt{nvdiffrast} to render a CCM and foreground mask, denoted by $\mathcal R_e(q)$. Starting from $q_t^{\mathrm{init}}$, we refine the configuration using the rendering-matching objective
\begin{equation}
 \widehat q_t=\arg\min_q\mathcal D\!\left(\mathcal R_e(q),(\widehat C_t,\widehat M_t)\right),
 \label{eq:solverrefine}
\end{equation}
where $\widehat M_t$ is the foreground mask of the predicted CCM and $\mathcal D$ measures canonical-coordinate and foreground-mask disagreement. Gradients through rendering and forward kinematics update $q$. Finally, we convert the recovered configurations into end-effector motions and gripper commands.

\subsection{Three Tasks, One Visual Action Interface}
\label{sec:tasks}

Mira-Action supports three applications by varying which RGB and CCM streams are observed and which are generated. All three use the formulation in Sec.~\ref{sec:conditional}. \vspace{-1em}

\paragraph{Action-conditioned world modeling.}
\label{sec:forward}

Given an initial RGB observation $I_0$, a CCM sequence $\actionmap_{1:T}$ specifying robot motion, and a task instruction $\ell$, the model predicts future RGB frames:
\begin{equation}
    p_\psi(I_{1:T}\mid I_0,\actionmap_{1:T},\ell).
    \label{eq:forward}
\end{equation}
The CCM sequence provides dense, pixel-aligned motion conditions, allowing the model to predict the corresponding scene and object dynamics. Given the corresponding joint configurations $q_{1:T}$, we construct the CCM sequence $\actionmap_{1:T}$ through forward kinematics and rendering, enabling imagined policy rollouts by predicting scene outcomes.

\paragraph{Action recovery from RGB video.}
\label{sec:backward}

Given an observed RGB video $I_{0:T}$ and a task instruction $\ell$, the model recovers the corresponding CCM sequence:
\begin{equation}
    p_\psi(\actionmap_{1:T}\mid I_{0:T},\ell).
    \label{eq:backward}
\end{equation}
The action decoder $D_e$ (Sec.~\ref{sec:actiondecoding}) then converts the predicted CCMs into executable actions $a_{1:T}$ for embodiment $e$. CCMs provide an explicit geometric intermediate for recovering robot actions from videos, rather than predicting low-dimensional commands directly from RGB. \vspace{-1em}

\paragraph{Joint video-action generation.}
\label{sec:joint}

Given an initial RGB observation $I_0$, its corresponding CCM $\actionmap_0$, and a task instruction $\ell$, the model jointly generates future RGB frames and CCMs:
\begin{equation}
 p_\psi(I_{1:T},\actionmap_{1:T}\mid I_0,\actionmap_0,\ell).
 \label{eq:jointgeneration}
\end{equation}
We render $\actionmap_0$ from the current joint configuration $q_0$ using the robot model and camera calibration. The two generated streams jointly describe robot motion and scene dynamics. To use the model as a policy, we decode the generated CCMs with either the neural decoder or the optimization-based solver and execute an action chunk. We then acquire a new RGB observation, render its CCM from the updated robot state, and repeat generation and execution.

\paragraph{Multi-embodiment learning.}
\label{sec:scaling}
For each embodiment $e$ in the training embodiment set $\mathcal{E}$, we render robot trajectories as CCMs using its canonical pose and normalization scale. This expresses motion across robots through a common pixel-aligned geometric representation with explicit surface correspondence, allowing a shared video model to train on mixed-embodiment data:
$\mathcal{L}_{\mathrm{mix}}=\sum_{e\in\mathcal{E}}\lambda_e\mathcal{L}_e$,
where $\lambda_e$ is the sampling proportion of embodiment $e$ and $\mathcal{L}_e$ is its training objective from Sec.~\ref{sec:conditional}. Canonical coordinates are defined within each embodiment. We choose the rest pose of one embodiment as a reference and align the rest poses of all other embodiments with it as closely as their geometry and joint limits allow. This alignment gives corresponding robot parts similar CCM colors and helps the model learn shared motion patterns.

\section{Experiments}
\label{sec:experiments}

We evaluate Mira-Action's action-decoding accuracy and its effectiveness in action-conditioned world modeling, action recovery from videos, and joint video-action generation. We further examine multi-embodiment learning and real-world policy execution.

\subsection{Experimental Setup}
\label{sec:expquestions}

We use Wan2.2-5B~\citep{wan} as the video backbone and DreamGen-style neural decoders~\citep{dreamgen} with approximately 0.5B parameters. Simulation experiments use RoboTwin2.0~\citep{chen2025robotwin}, which provides clean and random scenes; all simulation evaluations use random scenes. The three applications share eight representative tasks on Aloha-AgileX. The evaluations in Secs.~\ref{sec:representationexp} to \ref{sec:jointexp} share the same 800 random scenes (100 per task). For action-conditioned world modeling, Mira-Action and all baselines are trained for 1 epoch on 50 clean and 500 random demonstrations per task. Action recovery uses the same data, with Wan2.2 and the neural decoders trained for 5 epochs. For policy execution in Sec.~\ref{sec:jointexp}, Wan2.2 and the neural decoder are trained for 5 epochs on 50 clean demonstrations per task. We evaluate policies over 100 trials per task under this clean-to-random (C2R) setting to test generalization to out-of-distribution perturbations.

\subsection{Action Decoding across Visual Actions}
\label{sec:representationexp}

We compare action decoding accuracy across Masked Visual Actions (MVA), robot pointmaps, and CCMs. MVA retains robot RGB pixels using foreground masks; pointmaps store 3D positions in a world frame shared by the head and wrist views; CCMs store canonical surface coordinates. We use ground-truth representations reconstructed through the VAE, excluding video-generation errors. We compare neural decoding of MVA with both neural and solver-based decoding of pointmaps and CCMs. Since pointmaps store posed positions rather than surface identity, correspondence fitting is not applicable, so the pointmap solver uses rendering refinement only.

Table~\ref{tab:actiondecodingcomparison} shows that CCMs and pointmaps achieve comparable MAE with neural decoding, while CCMs yield higher replay success (91.4\% vs. 89.8\%). With solver-based decoding, CCMs achieve substantially lower MAE (0.00367 vs. 0.01055) and higher replay success (93.1\% vs. 90.8\%), highlighting the benefit of explicit canonical surface correspondence for geometric action recovery.

\begin{table}[t]
\centering
\small
\setlength{\tabcolsep}{3pt}
\renewcommand{\arraystretch}{0.95}
\caption{Action decoding from ground-truth visual action representations after VAE reconstruction in RoboTwin2.0. We report action MAE and full-episode replay success.}
\label{tab:actiondecodingcomparison}
\begin{tabular*}{\columnwidth}{@{\extracolsep{\fill}}lcc@{}}
\toprule
Representation + decoder & Action MAE$\downarrow$ $\pm$ SEM & Success (\%)$\uparrow$ \\
\midrule
MVA (neural) & 0.02293 ± 0.00073 & 79.0 \\
Pointmap (solver) & 0.01055 ± 0.00028 & 90.8 \\
Pointmap (neural) & 0.01300 ± 0.00053 & 89.8 \\
CCM (solver) & \textbf{0.00367 ± 0.00003} & \textbf{93.1} \\
CCM (neural) & 0.01315 ± 0.00058 & 91.4 \\
\bottomrule
\end{tabular*}
\vspace{-1em}
\end{table}

\subsection{Action-Conditioned World Modeling}
\label{sec:forwardexp}

\begin{figure}[t]
    \centering
    \includegraphics[width=\linewidth]{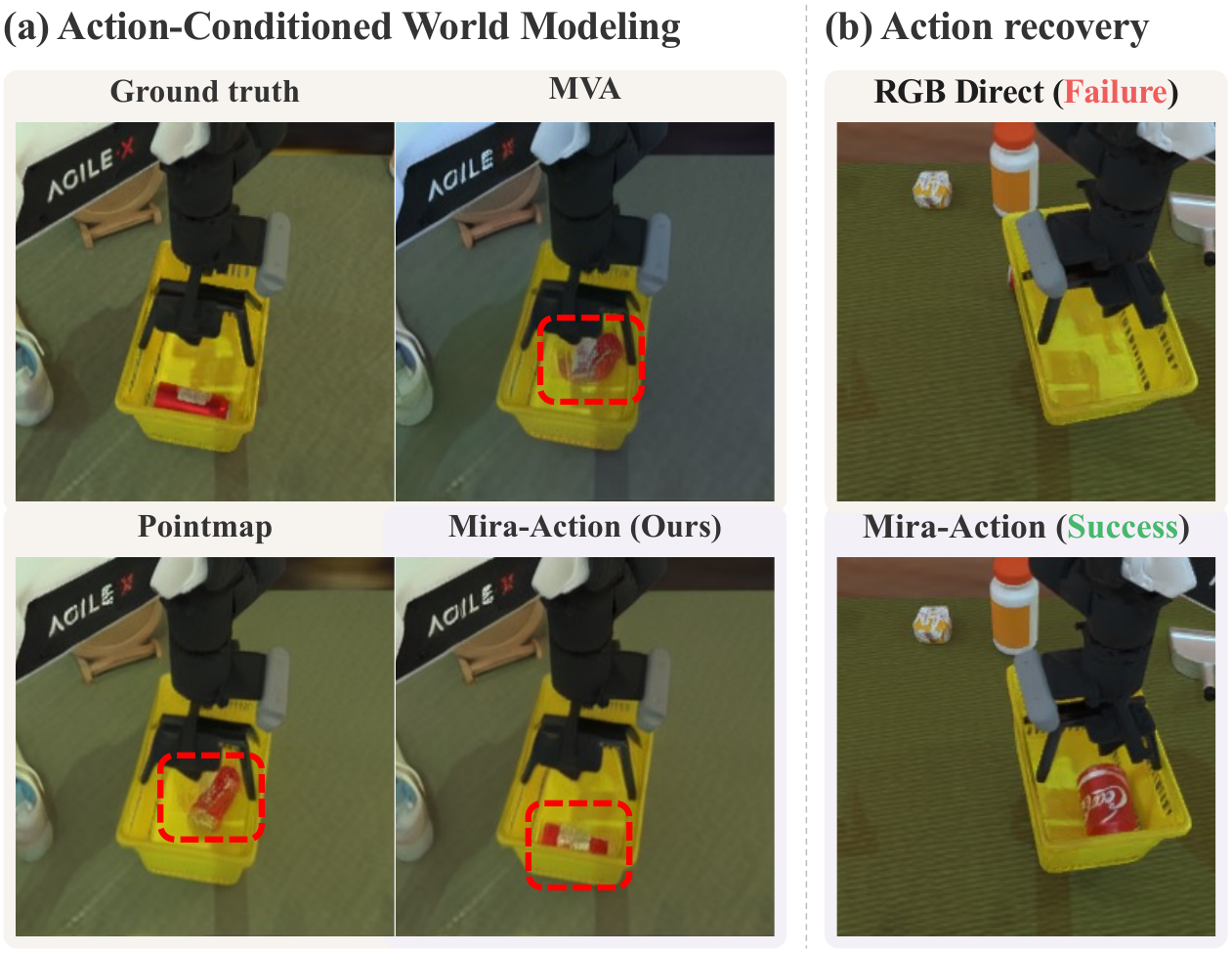}
    \caption{Qualitative comparisons on RoboTwin2.0. (a) Action-conditioned world modeling at the same timestep. Mira-Action generates object poses that better align with the ground truth. (b) Final states after replaying actions recovered from the same observed video. Mira-Action succeeds where RGB Direct Inverse fails.}
    \label{fig:forward_qualitative}
    \vspace{-1em}
\end{figure}

We compare Mira-Action with Wan2.2 image-to-video generation without action conditioning, Ctrl-World~\citep{ctrlworld}, MVA~\citep{maskedvisualactions}, and Pointmap under the same training and evaluation settings. MVA, Pointmap, and Mira-Action are initialized from the same pretrained Wan2.2 checkpoint. Table~\ref{tab:forward} shows that Mira-Action improves all three metrics over image-to-video generation and achieves the highest SSIM (0.8143) and PSNR (27.45\,dB), with the best average rank (1.33). These results support more faithful action-conditioned scene prediction. Figure~\ref{fig:forward_qualitative}(a) qualitatively shows that Mira-Action predicts future scenes more accurately than MVA and Pointmap.

\begin{table}[t]
\centering
\caption{Comparison of action-conditioned world modeling in RoboTwin2.0. LPIPS, SSIM, and PSNR measure fidelity on a common evaluation set. Avg. Rank averages each method's rank across the three metrics.}
\label{tab:forward}
\footnotesize
\setlength{\tabcolsep}{3pt}
\resizebox{\linewidth}{!}{%
\begin{tabular}{@{}lcccc@{}}
\toprule
Method & LPIPS$\downarrow$ $\pm$ SEM & SSIM$\uparrow$ $\pm$ SEM & PSNR$\uparrow$ $\pm$ SEM & Avg. Rank$\downarrow$\\
\midrule
Image-to-video & 0.1658 ± 0.0024 & 0.7674 ± 0.0027 & 24.6573 ± 0.0936 & 4.00\\
Ctrl-World & 0.2019 ± 0.0024 & 0.7481 ± 0.0030 & 24.2569 ± 0.0932 & 5.00\\
MVA & \textbf{0.1094 ± 0.0016} & 0.8094 ± 0.0025 & 26.6289 ± 0.0946 & 2.33\\
Pointmap & 0.1159 ± 0.0016 & 0.8111 ± 0.0026	& 27.2133 ± 0.0918 & 2.33\\
Mira-Action (Ours) & 0.1153 ± 0.0016 & \textbf{0.8143 ± 0.0025} & \textbf{27.4462 ± 0.0912} & \textbf{1.33}\\
\bottomrule
\vspace{-1.5em}
\end{tabular}%
}

\end{table}

\subsection{Action Recovery from RGB Videos}
\label{sec:backwardexp}

We compare direct RGB-to-action prediction (RGB Direct Inverse) with recovery through predicted CCMs (CCM Inverse with neural decoder), using the same observed videos and action space. Replay success measures task completion after executing each recovered episode.

CCM Inverse reduces MAE from 0.02229 to 0.01653 and improves replay success from 78.5\% to 88.5\% (Table~\ref{tab:inverse}), supporting CCMs as an effective intermediate for accurate action recovery. Figure~\ref{fig:forward_qualitative}(b) shows a successful Mira-Action replay where RGB Direct Inverse fails.

\begin{table}[t]
\centering
\small
\setlength{\tabcolsep}{3pt}
\renewcommand{\arraystretch}{0.95}
\caption{Comparison of action recovery from RGB videos in RoboTwin2.0. Success is measured by replaying the full recovered action sequence for each episode in simulation. GT Action replay uses the recorded expert actions.}
\label{tab:inverse}
\begin{tabular*}{\columnwidth}{@{\extracolsep{\fill}}lcc@{}}
\toprule
Inverse pipeline & Action MAE$\downarrow$ $\pm$ SEM & Success (\%)$\uparrow$\\
\midrule
GT Action replay & -- & 93.0 \\
RGB Direct Inverse & 0.02229 ± 0.00073 & 78.5 \\
CCM Inverse (Mira-Action) & \textbf{0.01653 ± 0.00071} & \textbf{88.5} \\
\bottomrule
\end{tabular*}
\vspace{-2em}
\end{table}

\subsection{Joint Video-Action Generation and Execution}
\label{sec:jointexp}
\label{sec:methodsuccess}

We evaluate original Wan2.2 initialization and robot-pretrained Wan2.2 initialization from OpenWAM Foundation~\citep{wang2026openwam}. Within each setting, Mira-Action's neural and solver variants share the same video backbone.\vspace{-1em}

\paragraph{Comparison of visual action representations.}
We compare MVA, Pointmap, and CCMs with matched architectures, initialization, training, and evaluation settings. Mira-Action (neural) achieves 48.1\% success versus 25.5\% for MVA and 31.9\% for Pointmap (Table~\ref{tab:methods}), suggesting that CCMs better support the adaptation of pretrained video backbones for robot action prediction. Mira-Action (solver) achieves 35.5\%, outperforming these baselines without additional decoder training.\vspace{-1em}

\paragraph{Comparison with WAM policies.}
Table~\ref{tab:methods} also compares Mira-Action with WAM policies, including Fast-WAM~\citep{fastwam}, X-WAM~\citep{X-WAM}, and OpenWAM. With robot pretraining, Mira-Action (neural) surpasses OpenWAM (45.1\%) by 3.0 percentage points. Without robot pretraining, both Mira-Action variants also outperform the corresponding WAM baselines. Together, these results support improved generalization to OOD perturbations under both initialization settings.


\begin{table*}[t]
\centering
\caption{Policy success rates (\%) on eight RoboTwin2.0 tasks in randomized scenes. The first two blocks compare methods without and with robot-data pretraining, respectively, under clean-to-random setting. The final block compares two decoders with the same generator after additional RGB-CCM pretraining. Mira-Action achieves the best performance among evaluated visual action representations and remains competitive with state-of-the-art world action models.}
\label{tab:methods}
\vspace{-5pt}
\footnotesize
\setlength{\tabcolsep}{3pt}
\renewcommand{\arraystretch}{1.0}
\resizebox{\textwidth}{!}{%
\begin{tabular}{@{}l*{9}{c}@{}}
\toprule
Method & \shortstack{Adjust\\Bottle} & \shortstack{Beat Block\\Hammer} & \shortstack{Click\\Bell} & \shortstack{Dump Bin\\Bigbin} & \shortstack{Move Playing\\Card Away} & \shortstack{Lift\\Pot} & \shortstack{Place Burger\\Fries} & \shortstack{Place Can\\Basket} & Overall \\
\midrule
\multicolumn{10}{l}{\textit{w/o robot pretrain}} \\
Fast-WAM~\citep{fastwam} & 0.0 & 0.0 & 7.0 & 0.0 & 0.0 & 0.0 & 0.0 & 0.0 & 0.9 \\
AHA-WAM~\citep{AHA-WAM} & 0.0 & 0.0 & 19.0 & \textbf{27.0} & 0.0 & 0.0 & 0.0 & 2.0 & 6.0 \\
Mira-Action (solver) & \underline{7.0} & \underline{4.0} & \textbf{51.0} & 15.0 & \underline{6.0} & \textbf{5.0} & \underline{17.0} & \underline{3.0} & \underline{13.5} \\
Mira-Action (neural) & \textbf{68.0} & \textbf{16.0} & \underline{38.0} & \underline{26.0} & \textbf{18.0} & \underline{4.0} & \textbf{29.0} & \textbf{6.0} & \textbf{25.6} \\
\midrule
\multicolumn{10}{l}{\textit{w/ robot pretrain}} \\
X-WAM~\citep{X-WAM} & 13.0 & 21.0 & 52.0 & 40.0 & 11.0 & 0.0 & 36.0 & 15.0 & 23.5 \\
WorldScape Policy 2.0~\citep{su2026worldscape_policy_2} & 40.0 & 27.0 & \textbf{94.0} & \textbf{74.0} & 40.0 & 0.0 & 51.0 & 10.0 & 42.0 \\
4D-WAM~\citep{4D-WAM} & 36.0 & \underline{28.0} & 77.0 & 57.0 & 35.0 & 9.0 & \textbf{72.0} & \textbf{51.0} & \underline{45.6} \\
\shortstack[l]{OpenWAM~\citep{wang2026openwam}} & 60.0 & \underline{28.0} & 65.0 & \underline{64.0} & 47.0 & 4.0 & 48.0 & \underline{45.0} & 45.1 \\
MVA (neural) & 40.0 & 20.0 & 31.0 & 16.0 & 37.0 & 5.0 & 51.0 & 4.0 & 25.5 \\
Pointmap (solver) & 46.0 & 11.0 & 35.0 & 13.0 & 17.0 & 1.0 & 5.0 & 2.0 & 16.3 \\
Pointmap (neural) & 45.0 & 14.0 & 47.0 & 27.0 & 29.0 & \underline{16.0} & 55.0 & 22.0 & 31.9 \\
Mira-Action (solver) & \underline{71.0} & 6.0 & \underline{79.0} & 34.0 & \textbf{53.0} & 1.0 & 29.0 & 11.0 & 35.5 \\
Mira-Action (neural) & \textbf{75.0} & \textbf{50.0} & 61.0 & 46.0 & \underline{52.0} & \textbf{16.0} & \underline{62.0} & 23.0 & \textbf{48.1} \\
\midrule
\multicolumn{10}{l}{\textit{w/ additional RGB-CCM pretraining (Sec.~\ref{sec:ccmpretrain})}} \\
Mira-Action (solver) & \underline{83.0} & \textbf{71.0} & \textbf{73.0} & \underline{63.0} & \textbf{88.0} & \underline{33.0} & \underline{67.0} & \textbf{40.0} & \textbf{64.75} \\
Mira-Action (neural) & \textbf{86.0} & \underline{40.0} & \underline{66.0} & \textbf{69.0} & \underline{85.0} & \textbf{37.0} & \textbf{81.0} & \underline{22.0} & \underline{60.75} \\
\bottomrule
\end{tabular}%
}
\vspace{-5pt}
\end{table*}

\subsection{Cross-Embodiment Action Representations}
\label{sec:cross}

We compare OpenWAM~\citep{wang2026openwam}, which predicts end-effector (EEF) poses, with Mira-Action, which decodes CCMs using a geometric solver. Both methods start from Wan2.2 and train for five epochs on 50 clean demonstrations per robot for each task. We evaluate each task on 100 random RoboTwin2.0 scenes per robot.\vspace{-1em}

\paragraph{Multi-embodiment training.}
We jointly train on Place Burger Fries across five robots. Mira-Action outperforms OpenWAM on all five, averaging 33.2\% success compared with 2.0\% (Table~\ref{tab:cross}(a)). These results suggest that CCMs provide an effective shared action representation for learning a single policy across robots. \vspace{-1em}

\paragraph{Zero-shot generalization.}
We evaluate on three tasks: Place Burger Fries, Click Bell and Dump Bin Bigbin. For each task, we hold out either Aloha-AgileX or Piper and train on the other four robots. At test time, the solver uses the held-out robot's geometry, kinematics, and camera calibration without training a new action decoder.

Averaged over the three tasks in Table~\ref{tab:cross}(b), Mira-Action scores 29.7\% on Aloha-AgileX and 13.0\% on Piper, compared with 11.3\% and 2.7\% for OpenWAM. The consistent gains across both held-out robots highlight Mira-Action’s potential for zero-shot transfer to unseen embodiments.

\begin{table}[t]
\centering
\caption{Cross-embodiment success rates (\%) for OpenWAM (EEF) and Mira-Action (CCM).}
\label{tab:cross}
\small
\setlength{\tabcolsep}{3pt}
\renewcommand{\arraystretch}{0.95}
\vspace{-4pt}
\begin{tabular*}{\columnwidth}{@{\extracolsep{\fill}}lcccc@{}}
\toprule
\multicolumn{5}{@{}l}{\textit{(a) Joint training ($5\!\rightarrow\!5$) on Place Burger Fries}} \\
Embodiment & \multicolumn{2}{c}{OpenWAM} & \multicolumn{2}{c@{}}{Mira-Action} \\
\midrule
Aloha-AgileX & \multicolumn{2}{c}{3.0} & \multicolumn{2}{c@{}}{46.0} \\
Piper & \multicolumn{2}{c}{0.0} & \multicolumn{2}{c@{}}{52.0} \\
Franka-Panda & \multicolumn{2}{c}{3.0} & \multicolumn{2}{c@{}}{38.0} \\
UR5-WSG & \multicolumn{2}{c}{1.0} & \multicolumn{2}{c@{}}{8.0} \\
ARX-X5 & \multicolumn{2}{c}{3.0} & \multicolumn{2}{c@{}}{22.0} \\
\midrule
\textbf{Overall} & \multicolumn{2}{c}{2.0} & \multicolumn{2}{c@{}}{33.2} \\
\midrule
\multicolumn{5}{@{}l}{\textit{(b) Zero-shot transfer ($4\!\rightarrow\!1$)}} \\
& \multicolumn{2}{c}{Aloha-AgileX} & \multicolumn{2}{c@{}}{Piper} \\
\cmidrule(lr){2-3}\cmidrule(lr){4-5}
Task & EEF & CCM & EEF & CCM \\
\midrule
Place Burger Fries & 6.0 & \textbf{22.0} & 0.0 & \textbf{3.0} \\
Click Bell & 11.0 & \textbf{43.0} & 2.0 & \textbf{24.0} \\
Dump Bin Bigbin & 17.0 & \textbf{24.0} & 6.0 & \textbf{12.0} \\
\midrule
\textbf{Overall} & 11.3 & \textbf{29.7} & 2.7 & \textbf{13.0} \\
\bottomrule
\end{tabular*}
\vspace{-2.5em}
\end{table}


\subsection{Real-World Experiments}
\label{sec:realworld}

\begin{figure}[t]
    \centering
    \begin{minipage}[b]{0.59\linewidth}
        \centering
        \includegraphics[width=\linewidth]{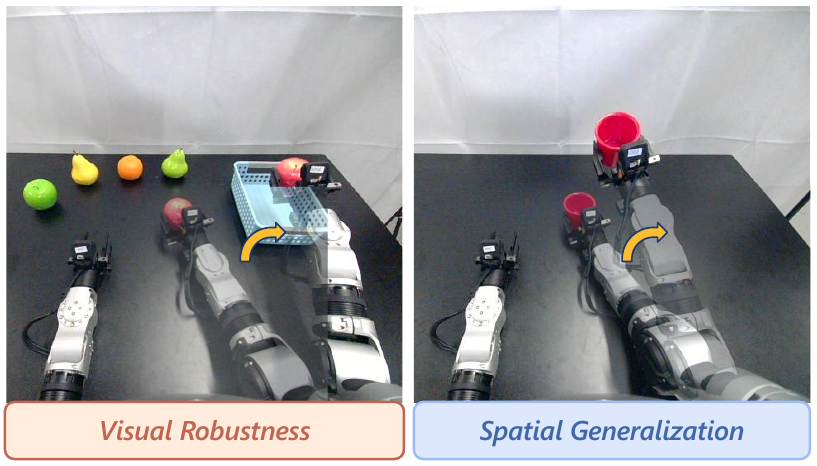}
    \end{minipage}\hfill
    \begin{minipage}[b]{0.39\linewidth}
        \centering
        \includegraphics[width=\linewidth]{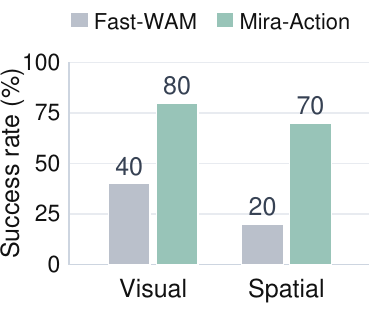}
    \end{minipage}
    \caption{Real-world evaluation on Unitree G1-D. Left: Two real-world task settings testing visual robustness and spatial generalization. Right: success rates over 10 trials per method and setting. Mira-Action outperforms Fast-WAM in both settings.}
    \label{fig:realworld}
    \vspace{-2em}
\end{figure}

To evaluate joint video-action generation for real-world policy execution, we evaluate Mira-Action with neural action decoding on a Unitree G1-D robot in two task settings (Figure~\ref{fig:realworld}), with 10 trials per task. Mira-Action's Wan2.2 backbone and neural decoder, as well as Fast-WAM, are each trained for five epochs on 50 expert trajectories per task. \textbf{Visual robustness:} The robot picks up an apple and places it in a basket. Training demonstrations contain only the target apple on the table, while test scenes include other fruits as task-irrelevant distractors. \textbf{Spatial generalization:} The robot picks up a cup, with its position varied at test time to assess generalization across target locations.

As shown in Figure~\ref{fig:realworld}, Mira-Action outperforms Fast-WAM~\citep{fastwam} in both settings, improving success from 40.0\% to 80.0\% for visual robustness and from 20.0\% to 70.0\% for spatial generalization. These results suggest stronger robustness to out-of-distribution perturbations in real-world manipulation.

\subsection{Ablation Study and Analysis}
\label{sec:ablations}

\paragraph{Effect of joint RGB-CCM generation.}
For policy execution, generating CCMs alone is sufficient to obtain executable actions through the action decoder. We compare this variant with joint RGB-CCM generation, keeping the conditioning inputs, Wan2.2 initialization, training data, prediction horizon, and trained neural decoder fixed. 

As shown in Table~\ref{tab:jointablation}(a), joint generation improves foreground Mask IoU against ground-truth CCMs at matched timesteps from 0.8004 to 0.8183. This suggests that jointly modeling scene and object dynamics helps predict robot motion consistent with the demonstrated task. Average C2R success across eight tasks also increases from 43.1\% to 48.1\%, suggesting that improved CCM generation translates into better decoded actions. \vspace{-1em}

\paragraph{Effect of solver components.}

We compare coarse initialization alone, fine refinement initialized from the previous frame, and the full two-stage solver (Table~\ref{tab:solverablation}(b)). The results show that fine refinement is key to successful execution, while coarse initialization adds a modest gain. \vspace{-1.5em}

\begin{table}[!t]
\centering
\caption{Ablations on eight RoboTwin2.0 tasks under C2R evaluation. (a) Joint generation: foreground Mask IoU and average policy success. (b) Solver components: policy success.}
\label{tab:jointablation}
\label{tab:solverablation}
\small
\setlength{\tabcolsep}{3pt}
\renewcommand{\arraystretch}{0.95}
\vspace{-4pt}
\begin{tabular*}{\columnwidth}{@{\extracolsep{\fill}}lcc@{}}
\toprule
\multicolumn{3}{@{}l}{\textit{(a) Joint generation}} \\
Generation & Mask IoU$\uparrow$ $\pm$ SEM & Success (\%)$\uparrow$ \\
\midrule
CCM only & 0.8004 ± 0.0015 & 43.1 \\
RGB + CCM & \textbf{0.8183 ± 0.0012} & \textbf{48.1} \\
\midrule
\multicolumn{3}{@{}l}{\textit{(b) Solver components}} \\
\multicolumn{2}{@{}l}{Solver variant} & Success (\%)$\uparrow$ \\
\midrule
\multicolumn{2}{@{}l}{Coarse initialization only} & 3.3 \\
\multicolumn{2}{@{}l}{Previous-frame init. + refinement} & 33.9 \\
\multicolumn{2}{@{}l}{Full solver} & \textbf{35.5} \\
\bottomrule
\end{tabular*}
\vspace{-1em}
\end{table}

\begin{table*}[t]
\centering
\small
\caption{\textbf{RGB-CCM pretraining data for Mira-Action.} We use DROID demonstrations with PointWorld~\citep{pointworld} calibration and AgiBot World Beta tabletop episodes with DreamTrue~\citep{li2026dreamtrue} calibration for all cameras. \emph{Fraction} is the percentage of windows from each source.}
\label{tab:ccmpretraindata}
\vspace{-4pt}
\setlength{\tabcolsep}{3pt}
\renewcommand{\arraystretch}{1.0}
\begin{tabular*}{\textwidth}{@{\extracolsep{\fill}}llclrrrrr@{}}
\toprule
& & & & \multicolumn{3}{c}{\textbf{Retained data}} & \multicolumn{2}{c}{\textbf{Training windows}} \\
\cmidrule(lr){5-7}\cmidrule(l){8-9}
\textbf{Source} & \textbf{Domain} & \textbf{Arms} & \textbf{Views per window} & Episodes & Frames & Hours & Count & Fraction (\%) \\
\midrule
DROID & Real & 1 & External + wrist & 35,758 & 10,447,039 & 290.20 & 2,602,738 & 50.25 \\
AgiBot World Beta & Real & 2 & Head + two wrists & 4,140 & 4,733,590 & 87.66 & 1,174,093 & 22.67 \\
\addlinespace[2pt]
TableVerse (Franka) & Simulation & 1 & External + wrist & 23,804 & 3,615,595 & 100.43 & 898,005 & 17.34 \\
TableVerse (ALOHA) & Simulation & 2 & Head + two wrists & 15,698 & 2,034,362 & 48.48 & 504,637 & 9.74 \\
\midrule
\multicolumn{4}{@{}l}{\textbf{Total}} & \textbf{79,400} & \textbf{20,830,586} & \textbf{526.77} & \textbf{5,179,473} & \textbf{100.00} \\
\bottomrule
\end{tabular*}
\end{table*}

\paragraph{Effect of CCM prediction quality on solver success.}
Across 800 episodes, we compare generated CCMs with expert-trajectory CCMs at matched timesteps, up to expert completion. Failed solver rollouts have lower foreground IoU (0.7629 vs. 0.8634) and higher normalized L1 error (0.1674 vs. 0.1078) than successful ones. This suggests CCM prediction quality is a bottleneck, highlighting the importance of accurate CCM prediction.

\subsection{Multi-Embodiment RGB-CCM Pretraining}
\label{sec:ccmpretrain}

To explore Mira-Action's scalability, we pretrain on 79,400 episodes for joint RGB-CCM prediction.\vspace{-0.85em}

\paragraph{Pretraining data.}
To encourage generalization across robots and scenes, we extend cross-embodiment training to both real and simulated trajectories (Table~\ref{tab:ccmpretraindata}). Our real-world data include 35,758 successful single-arm DROID~\citep{droid} episodes with PointWorld~\citep{pointworld} calibration for two external cameras and one wrist camera. For dual-arm manipulation, we select 4,140 AgiBot World Beta~\citep{agibotworld2025} tabletop episodes with DreamTrue~\citep{li2026dreamtrue} calibration for the head and both wrist cameras.

To diversify object layouts, we use 3,992 TableVerse~\citep{wang2026tableverse} scenes to generate manipulation trajectories for Franka and ALOHA in MuJoCo~\citep{todorov2012mujoco}. From two tabletop views and an object list, GPT-6.2~Astra proposes manipulation tasks. We vary object positions and use inverse kinematics to plan action trajectories and retain 39,502 episodes.\vspace{-0.85em}

\paragraph{Aligning canonical poses across embodiments.}
To facilitate the learning of shared motion patterns across embodiments, we align each robot's rest pose with ALOHA's when computing canonical coordinates (Eq.~\ref{eq:canonical}). This alignment assigns similar CCM colors to corresponding robot parts, encouraging the model to transfer motion knowledge across embodiments. Franka's single arm aligns with ALOHA's left arm. For dual-arm robots, we align both arms with their counterparts. We match arm and gripper orientations as closely as geometry and joint limits allow.

\paragraph{Window sampling.}
For each trajectory, we draw an initial offset uniformly from $\{0,1,2,3\}$ frames. Each window contains nine frames ($t,t+4,\ldots,t+32$). We use a window stride of four to reduce training time per epoch while retaining nearly the same temporal coverage of each trajectory as a stride of one. DROID provides two external views and one wrist view per episode. To reduce training cost while preserving viewpoint diversity, we retain the wrist view and sample one external view uniformly at random for each window. Each external view appears in roughly half of the DROID windows. We shuffle all 5,179,473 windows without reweighting sources.\vspace{-0.85em}

\paragraph{Pretraining.}
We initialize Wan2.2 from OpenWAM Foundation~\citep{wang2026openwam} and pretrain it for one epoch on 32 NVIDIA A800 GPUs. We use FSDP~\citep{zhao2023fsdp} with hybrid sharding and a global batch size of 1,344.

\paragraph{Policy performance after pretraining.}
We finetune the pretrained backbone for five epochs on 50 clean demonstrations per RoboTwin2.0 task. Compared with direct finetuning from OpenWAM Foundation, success rises from 48.1\% to 60.75\% with the neural decoder and from 35.5\% to 64.75\% with the solver (Table~\ref{tab:methods}). These gains suggest that Mira-Action can benefit from larger-scale RGB-CCM pretraining. Surprisingly, the solver's overall success rate now exceeds that of the neural decoder by 4.0 points. We hypothesize that the pretrained video backbone can generalize to new scenes and predict accurate CCMs from the initial observation. The solver can exploit this generalization by recovering actions directly from the predicted surface correspondences and robot kinematics, whereas the neural decoder may favor motions common in its training data.

\section{Conclusion}
\label{sec:conclusion}

We presented Mira-Action, a visual action representation that encodes robot motion as pixel-aligned canonical coordinate maps (CCMs) in a normalized canonical robot space. By encoding actions in pixel space, Mira-Action enables pretrained video models to support robotic world modeling. Mira-Action improves performance in action-conditioned world modeling, action recovery from videos, and policy execution through joint video-action prediction by providing a geometric representation with consistent surface correspondence. By decoding generated CCMs with a neural decoder or an optimization-based solver, Mira-Action can also serve as a policy, with the solver requiring no additional action-decoder training. Experiments on RoboTwin2.0 and real-world tasks demonstrate its effectiveness under out-of-distribution perturbations. Further RGB-CCM pretraining experiments suggest that Mira-Action is scalable.

\clearpage

{\small
\bibliographystyle{ieeenat_fullname}
\bibliography{main}
}
\end{document}